\PassOptionsToPackage{preprint}{aaai2027}
\newcommand{\appendixnote}[1]{#1}
\documentclass[letterpaper]{article} 
\usepackage{aaai2027} 
\usepackage[hyphens]{url} 
\usepackage{graphicx} 
\usepackage{natbib} 
\usepackage{caption} 
\usepackage{amsmath}
\usepackage{amssymb}
\usepackage{algorithm}
\usepackage{algorithmic}
\usepackage{booktabs}
\usepackage{colortbl}
\usepackage{afterpage}

\newcommand{\method}{R\textsuperscript{3}-LoRA}
\providecommand{\appendixnote}[1]{}
\newcommand{\fulltabcite}[1]{\citep{#1}}
\DeclareMathOperator*{\TopK}{TopK}
\DeclareMathOperator*{\Mean}{mean}
\DeclareMathOperator{\Round}{round}
\DeclareMathOperator{\Diag}{diag}
\newcommand{\Ind}{\mathbf{1}}

\title{Rank Directions Matter: Retaining, Reallocating, and Reactivating LoRA Directions for Continual Learning}
\author{
    Hao Yu\textsuperscript{\rm 1,2},
    Quan Cheng\textsuperscript{\rm 1,2},
    Lijun Zhang\textsuperscript{\rm 1,2}\corresponding
}
\affiliations{
    \textsuperscript{\rm 1}State Key Laboratory of Novel Software Technology, Nanjing University, Nanjing, China\\
    \textsuperscript{\rm 2}School of Artificial Intelligence, Nanjing University, Nanjing, China\\
    \{yuhao, chengq, zhanglj\}@lamda.nju.edu.cn
}

\begin{document}

\maketitle

\begin{abstract}
Continual learning (CL) requires models to learn from sequential tasks while
preserving knowledge acquired from earlier tasks. Low-rank adaptation (LoRA)
adapts foundation models parameter-efficiently, yet sequentially updating a
shared adapter can overwrite earlier knowledge, whereas accumulating
task-specific components increases storage and may require component routing
at inference. Within a shared adapter, LoRA's rank-one
decomposition lets us select a fixed number of active directions from a
persistent pool. Under this global budget, preserving important
directions shrinks trainable capacity as module demands shift, while
deactivating unselected directions removes the gradients needed to assess
their relevance to subsequent tasks. We formulate continual LoRA as temporal role allocation and propose
\method{}, which
\textbf{Retains}, \textbf{Reallocates}, and \textbf{Reactivates} directions.
It retains historically important directions, scores active candidates using
history and current-task sensitivity, and scores inactive candidates using
module-conditioned evidence. Both groups then compete globally for the
remaining slots across modules.
\method{} stores no past training examples and uses a single shared adapter
without task-dependent routing at inference. Experiments on CLIP-based
class-incremental learning and multimodal continual instruction tuning
demonstrate improved continual performance, with reduced adaptation storage
and efficient merged inference in the latter setting.
\end{abstract}

\section{Introduction}

Deep neural networks perform well when training data are independently and
identically distributed \citep{he2016deep,dosovitskiy2021image}. However,
real-world environments are dynamic, requiring models to learn sequential tasks
with shifting distributions. In continual learning (CL), models must acquire
new knowledge from such sequences while preserving earlier capabilities
\citep{mccloskey1989catastrophic,delange2021continual,masana2023class}.
The central challenge is balancing stability and plasticity: adapting to the
current task without overwriting prior knowledge.

Large pretrained models provide transferable representations for continual
adaptation, motivating parameter-efficient CL methods that freeze the backbone
and optimize lightweight prompts, adapters, or low-rank adaptation (LoRA)
modules \citep{hu2022lora}. Sequential updates to a shared LoRA adapter can
overwrite earlier knowledge, whereas task-specific components \citep{huai2025cl,guo2025hide},
task-wise low-rank updates \citep{wu2025sd}, or hybrid shared and task-specific
adapters \citep{he2025cllora} manage capacity at the task or adapter level,
increasing adaptation parameters as tasks accumulate and often requiring
component selection or aggregation at inference.

Within a shared adapter, LoRA's rank-one terms provide finer-grained units of
adaptation. Selecting a fixed global number of active directions from a
persistent pool poses three coupled challenges. First, directions important to
earlier tasks should remain stable. Second, retaining them leaves fewer
trainable slots as demands shift across layers and projections, for instance
when a stream moves from visual recognition to compositional reasoning. A
preset rank per module limits where these slots can move. Third, the fixed budget masks unselected directions, cutting off the gradients
that would otherwise reveal their relevance to later tasks.

We formulate continual LoRA as temporal role allocation over persistent
rank-one directions and propose \method{}, which \textbf{Retains}, \textbf{Reallocates},
and \textbf{Reactivates} them. At each task, it reserves directions with high
historical scores and measures current-task sensitivity in a brief scoring
phase. Inactive candidates receive re-entry scores combining historical
evidence with active directions' sensitivity in their host module. All
unreserved candidates compete for the remaining slots across modules, giving each
direction a retained, trainable, or inactive role. Training stores no past
examples, and one shared adapter serves all tasks without task-dependent
routing at inference.

\noindent In summary, our main contributions are as follows:
\begin{itemize}
\item We formulate continual LoRA as temporal role allocation
over a persistent pool of rank-one directions, with a fixed
global active-rank budget and flexible per-module ranks.
\item We introduce \method{}, which retains historically
important directions and uses current-task sensitivity and
module-conditioned re-entry scores to reallocate the remaining
rank globally without auxiliary losses.
\item Experiments on CLIP-based class-incremental learning and multimodal
continual instruction tuning show consistent overall gains over strong
baselines. We ablate each component and measure storage and inference
efficiency.
\end{itemize}

\section{Related Work}

\paragraph{Continual learning.}
Continual learning (CL) aims to learn a sequence of tasks from
non-stationary data streams without catastrophic forgetting
\citep{delange2021continual,masana2023class}.  Existing methods are
commonly grouped into regularization-based, replay-based, and
architecture-based approaches.  Regularization-based methods penalize changes to parameters
important for previous tasks
\citep{kirkpatrick2017overcoming,aljundi2018memory}.  Replay-based methods
revisit stored examples or representations from earlier tasks
\citep{rebuffi2017icarl,buzzega2020dark}.  Architecture-based methods
isolate task-specific parameters or expand capacity over time
\citep{yoon2018lifelong}.

\paragraph{Vision-language continual learning.}
Pretrained vision-language models provide transferable cross-modal
representations for continual adaptation across recognition and
instruction-following tasks \citep{radford2021learning}.
In CLIP-based class-incremental learning (CIL), SimpleCIL
\citep{zhou2023revisiting} constructs
classifiers from frozen pretrained features.  BOFA \citep{li2026bofa}
adapts CLIP's bridge layer and combines visual and textual prototypes.
Multimodal continual instruction tuning spans heterogeneous tasks. CoIN
\citep{chen2024coin} establishes the benchmark and a
mixture-of-LoRA-experts baseline.  Subsequent methods organize adaptation
through dual-momentum experts in CL-MoE \citep{huai2025cl}, task-specific
expansion and fusion in HiDe-LLaVA \citep{guo2025hide}, or modality-guided
prompts in ModalPrompt \citep{zeng2025modalprompt}.

\paragraph{Parameter-efficient continual learning.}
L2P \citep{wang2022learning} and DualPrompt \citep{wang2022dualprompt}
retrieve task-relevant prompts from learned pools; CODA-Prompt
\citep{smith2023coda} composes prompt components through input-conditioned
attention.  EASE \citep{zhou2024ease} expands a collection of task-adapted
subspaces over time.  SD-LoRA \citep{wu2025sd} incrementally adds
task-wise low-rank components and decouples their direction and magnitude.
CL-LoRA \citep{he2025cllora} combines task-shared and task-specific
adapters. MoSLoRA mixes low-rank subspaces \citep{wu2024moslora}, and
DoMIX combines domain-specific LoRA knowledge for downstream tasks
\citep{kim2025domix}. PCLR routes inputs to rank experts and compresses
past knowledge through distillation \citep{meng2026pclr}.
\citet{fa2026decomposing} select rank-one experts with the [CLS] token and
encourage cross-task orthogonality. \citet{qiao2024learn} transfer
sensitivity-ranked low-rank triplets. KeepLoRA projects gradients away from
pretrained principal and past-task feature subspaces \citep{luo2026keeplora}.
\method{} instead uses retained-first allocation and module-conditioned
re-entry in one persistent pool under a fixed global active-rank budget,
sharing a final mask across inputs without expert routing or task-specific
expansion.

\section{Method}
\label{sec:method}

In this section, we present \method{}, which assigns temporal roles to persistent LoRA
directions under a fixed global active-rank budget.  Retain
preserves historically important directions, Reallocate redistributes
unreserved rank capacity across modules, and Reactivate allows inactive
directions to re-enter global competition.

\begin{figure*}[t]
\centering
\includegraphics[width=\textwidth]{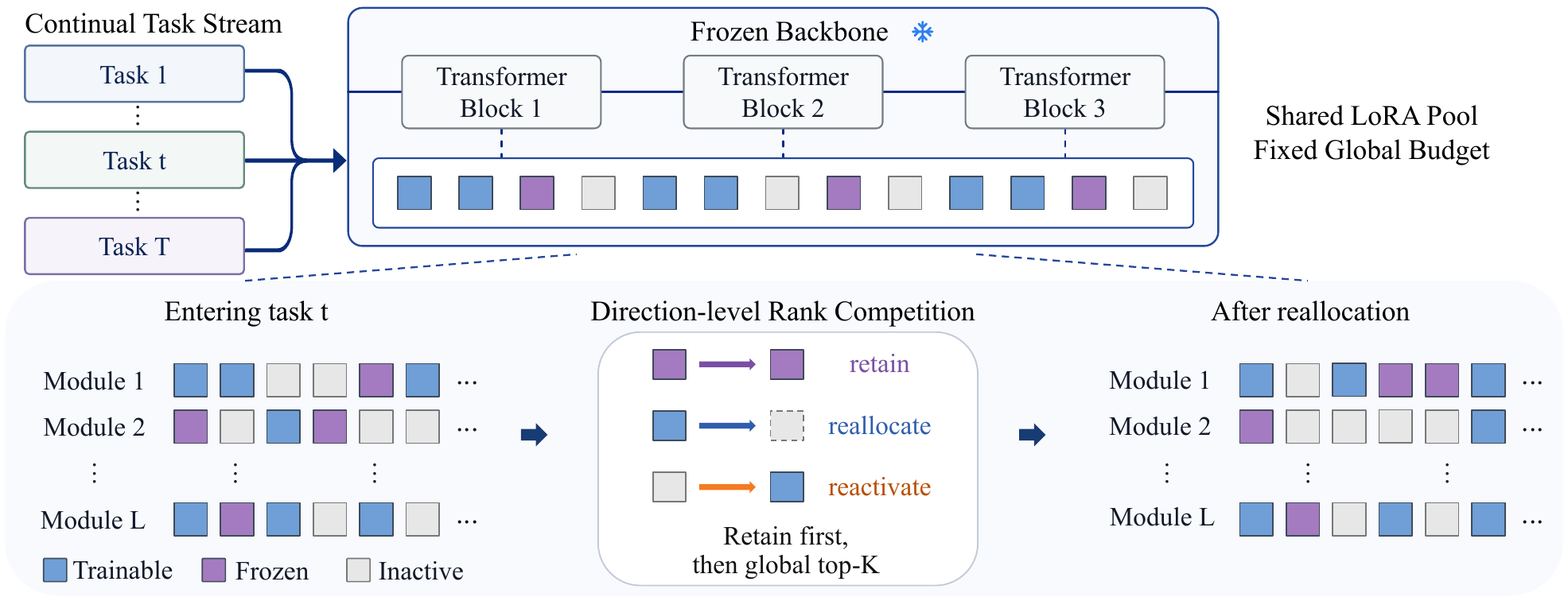}
\caption{Overview of \method{}.  The method manages a shared persistent
LoRA pool under a fixed global budget by retaining important directions,
reallocating unreserved rank across modules, and scoring inactive directions
for re-entry. The left panel shows the roles at the end of task $t-1$;
the right shows the new roles for task $t$. Both display 11 active directions.
Retain can reserve an inactive direction (gray) with a high historical score
and freeze it (purple) when the new mask activates it.}
\label{fig:overview}
\end{figure*}

\subsection{Preliminaries}

\paragraph{Continual learning.}
The model learns from $T$ sequential tasks with datasets
$\{\mathcal D_1,\ldots,\mathcal D_T\}$.  At task $t$,
$\mathcal D_t=\{(\mathbf x_j,y_j)\}_{j=1}^{N_t}$ contains $N_t$ examples,
where $\mathbf x_j$ is an input and $y_j$ its target.  Only
$\mathcal D_t$ is available for training; data from earlier tasks cannot be
revisited.  Let $f_\theta$ denote the model with trainable adapter parameters
$\theta$.  It minimizes
\begin{equation}
\mathcal L_t(\theta)
=
\mathbb E_{(\mathbf x,y)\sim\mathcal D_t}
\big[\ell(f_\theta(\mathbf x),y)\big].
\label{eq:cl-objective}
\end{equation}
Here $\ell$ is the per-example loss. We assume known task boundaries and,
for the linear retention schedule (Sec.~\ref{sec:temporal-allocation}), a
known training horizon. The shared adapter uses no task identity at inference.
The objective is to learn each task while preserving earlier performance.

\paragraph{Vanilla LoRA.}
Low-rank adaptation (LoRA) \citep{hu2022lora} parameterizes a weight update
with two low-rank matrices
$\mathbf A\in\mathbb R^{d_{\mathrm{in}}\times r}$ and
$\mathbf B\in\mathbb R^{r\times d_{\mathrm{out}}}$, where
$r\ll\min(d_{\mathrm{in}},d_{\mathrm{out}})$.  During training, the
pretrained weight
$\mathbf W\in\mathbb R^{d_{\mathrm{in}}\times d_{\mathrm{out}}}$ remains
frozen while $\mathbf A$ and $\mathbf B$ are optimized.  We initialize
$\mathbf A$ with Kaiming uniform \citep{he2015delving} and, in standard LoRA, set
$\mathbf B=\mathbf 0$.  For input
$\mathbf x\in\mathbb R^{d_{\mathrm{in}}}$, the forward pass is
\begin{equation}
\mathbf y
=
\mathbf x\left(\mathbf W+\frac{\alpha}{r}\mathbf A\mathbf B\right).
\label{eq:vanilla-lora}
\end{equation}
Here $\alpha$ scales the update. The expansion
$\mathbf A\mathbf B=\sum_{k=1}^{r}\mathbf a_k\mathbf b_k^\top$ shows that
conventional LoRA trains the same $r$ rank-one terms per module on every task.

\subsection{Persistent Direction Pool}

We apply LoRA to $L$ selected linear projections in the model and refer
to them as target modules.  \method{} makes this
allocation dynamic by treating the rank-one terms as persistent units.  For
one target module, we instantiate $n$ candidate terms with
$\mathbf A\in\mathbb R^{d_{\mathrm{in}}\times n}$,
$\mathbf B\in\mathbb R^{n\times d_{\mathrm{out}}}$, learnable coefficients
$\mathbf g\in\mathbb R^n$, and a binary activity mask
$\mathbf m\in\{0,1\}^n$.  Inspired by the rank-one expansion of SVD, we
parameterize the masked LoRA update as
\begin{equation}
\Delta\mathbf W(\mathbf m)
=
\frac{\alpha}{n}
\mathbf A\Diag(\mathbf m\odot\mathbf g)\mathbf B.
\label{eq:compact-lora}
\end{equation}
The $k$-th coordinate contributes $(\alpha/n) m_k g_k \mathbf a_k \mathbf b_k^\top$,
where $\mathbf a_k$ is column $k$ of
$\mathbf A$ and $\mathbf b_k^\top$ is row $k$ of $\mathbf B$.  We refer to
the triplet $(\mathbf a_k,g_k,\mathbf b_k)$ as a \emph{rank direction}.
The coefficient $g_k$ serves as a direction-level amplitude that scales the
corresponding rank-one factor.  We initialize $\mathbf g$ to one.  The fixed
denominator $n$ prevents mask changes from altering the LoRA scaling.

Across all target modules, we assign each direction a global index $i$, use
$(\mathbf a_i,g_i,\mathbf b_i)$ for its three factors, and write $\ell(i)$
for its module.  If module $\ell$ contains $n_\ell$ directions, the shared
pool has $N=\sum_{\ell=1}^{L}n_\ell$ directions.  At task $t$,
$\mathcal S_t$ denotes the active set and induces the mask
$m_i=\Ind[i\in\mathcal S_t]$.  We enforce $|\mathcal S_t|=R$, where $R$ is
the fixed global active-rank budget.  Within $\mathcal S_t$,
$\mathcal F_t\subseteq\mathcal S_t$ denotes the retained set, and
$\mathcal P_t=\mathcal S_t\setminus\mathcal F_t$ denotes the trainable set.
Directions outside $\mathcal S_t$ are inactive.  These sets specify the
temporal role of every direction at task $t$.

\subsection{Temporal Direction Allocation}
\label{sec:temporal-allocation}

\method{} uses a retained-first transition at each task boundary.  Retain
reserves directions supported by completed tasks before unreserved slots
are assigned.  A short scoring phase then
provides current evidence: Reallocate distributes the unreserved active rank
across modules, while Reactivate estimates re-entry scores for masked
directions.  One global selection determines the resulting active set.  This
task-level transition is illustrated in Figure~\ref{fig:overview}.

\paragraph{Sensitivity scores.}
To quantify the importance of each active rank direction for the current task,
we use a sensitivity score inspired by AdaLoRA's triplet-wise importance
estimation \citep{zhang2023adalora}.  The score is computed from the
parameter--gradient products of the direction's three factors:
\begin{equation}
\begin{aligned}
\delta_i
&=\frac{m_i}{3}\Big(
\Mean|\mathbf a_i\odot\nabla_{\mathbf a_i}\mathcal L_t|
+|g_i\nabla_{g_i}\mathcal L_t|\\
&\hspace{17mm}
+\Mean|\mathbf b_i\odot\nabla_{\mathbf b_i}\mathcal L_t|
\Big),
\end{aligned}
\label{eq:compact-score}
\end{equation}
where the parameter--gradient products approximate the first-order loss change
under direction attenuation, and the means normalize the vector factors for
width. We reset the exponential moving average (EMA) $s_i$ at each task.
During the initial scoring fraction $\tau\in(0,1)$, we update
$s_i\leftarrow\beta s_i+(1-\beta)\delta_i$ for $i\in\mathcal S_{t-1}$
using Eq.~\eqref{eq:compact-score}. These scores select $\mathcal S_t$ once,
after which only directions in $\mathcal S_t$ continue updating $s_i$.

\paragraph{Historical scores.}
For each direction, $h_i\geq0$ summarizes evidence from completed tasks and is
initialized to zero before the task stream.  After task $t$, only directions
selected in $\mathcal S_t$ update history:
\begin{equation}
h_i
\leftarrow
\max\left\{h_i,\Ind[i\in\mathcal S_t]s_i\right\}.
\label{eq:compact-history}
\end{equation}
The maximum preserves the strongest completed-task evidence for each
direction, so a lower score on a later task does not erase earlier evidence.
Thus, when task $t$ begins, $h_i$ contains only completed-task evidence and
determines retention independently of the task-$t$ scores.

\paragraph{Retain.}
Ranking all directions only by the current task can displace directions that
remain important to earlier tasks.  Retain therefore reserves the directions with the largest
positive historical scores:
\begin{equation}
\mathcal F_t
=
\TopK_{i:\,h_i>0}
\left(h_i,K_t\right).
\label{eq:compact-retain}
\end{equation}
We set $K_t=\min\{\operatorname{round}(p_tR),|\{i:h_i>0\}|\}$ using the
linearly increasing retention ratio
$p_t=p_{\min}+(p_{\max}-p_{\min})(t-1)/\max(T-1,1)$.  This schedule leaves more of
the active budget trainable early in the stream and progressively strengthens
retention as evidence from completed tasks accumulates.  The positive-score
cap ensures that only historically supported directions are reserved. Under
pre-scoring retention (Algorithm~\ref{alg:r3lora-stream}), retained entering-active
directions remain measurable while frozen. Retained
entering-inactive directions reserve slots while masked until allocation.
Only completed-task scores determine $\mathcal F_t$.
Section~\ref{sec:continual-training} gives the timing for CLIP-CIL.

\paragraph{Reallocate.}
After Retain fixes the stability budget, the remaining slots provide plastic
capacity for the current task.  Rather than preserving a preset rank in every
module, Reallocate lets all unreserved candidates compete globally.  For an
unreserved direction that is active at task entry, we define
\begin{equation}
q_i=s_i+h_i,
\qquad
i\in\mathcal S_{t-1}\setminus\mathcal F_t.
\label{eq:active-allocation-score}
\end{equation}
This score favors directions supported by the current task without discarding
evidence accumulated from earlier tasks.  Entering-inactive directions require
a different score because they are masked during the scoring phase.

\begin{algorithm}[!t]
\caption{\method{} over a Continual Task Stream}
\label{alg:r3lora-stream}
\begin{algorithmic}[1]
\REQUIRE $\{\mathcal D_t\}_{t=1}^{T}$; shared direction pool;
$\mathcal S_0$; $R$; $\{K_t\}_{t=1}^{T}$; scoring fraction $\tau$
\STATE Initialize $h_i\leftarrow0$ for every direction $i$
\FOR{$t=1,\ldots,T$}
    \STATE Select $\mathcal F_t$ using Eq.~\eqref{eq:compact-retain}
    \STATE Freeze $\mathcal F_t\cap\mathcal S_{t-1}$; reserve
    $\mathcal F_t\setminus\mathcal S_{t-1}$ while keeping it masked
    \STATE Reset current score $s_i\leftarrow0$
    \FOR{the first $\tau$ fraction of task $t$}
        \STATE Update $\mathcal S_{t-1}\setminus\mathcal F_t$, compute $\delta_i$
        via Eq.~\eqref{eq:compact-score}, and update the EMA $s_i$ for
        $i\in\mathcal S_{t-1}$
    \ENDFOR
    \STATE Compute the module statistics and $q_i$ using
    Eqs.~\eqref{eq:active-allocation-score}--\eqref{eq:inactive-reentry-score}
    \STATE Select $\mathcal P_t$ using Eq.~\eqref{eq:plastic-selection} and
    form $\mathcal S_t$ using Eq.~\eqref{eq:global-allocation}
    \STATE Activate and freeze $\mathcal F_t$
    \STATE Update $\mathcal P_t$ and continue updating $s_i$ for
    $i\in\mathcal S_t$ during the remaining steps
    \STATE Update $h_i$ using Eq.~\eqref{eq:compact-history}
\ENDFOR
\RETURN The shared direction pool and final active set $\mathcal S_T$
\end{algorithmic}
\end{algorithm}

\paragraph{Reactivate.}
Masked directions lack current-task gradients. Let $\bar s$ and $\bar s_\ell$
denote global and within-module means of positive $s_i$ over $\mathcal S_{t-1}$.
An empty local mean defaults to $\bar s$, an empty global mean to zero.
Let $d_\ell\ge0$ measure module demand. For each unreserved
$i\notin\mathcal S_{t-1}$, we set
\begin{equation}
q_i = \max\!\left\{h_i,\, \rho \max(\bar{s}, \bar{s}_{\ell(i)})\right\} +
\lambda d_{\ell(i)}.
\label{eq:inactive-reentry-score}
\end{equation}
The maximum preserves any historical score above the module-conditioned floor,
while the demand term favors responsive modules. In UCIT, let $U$ contain the
last $B_G=1$ scoring step. Then $d_\ell=B_G^{-1}\sum_{u\in U}D_{\ell,u}$,
where $D_{\ell,u}$ averages positive $\delta_i$ for entering-active directions
in module $\ell$ (zero if empty). If all modules give zero, UCIT uses mean
absolute adapter gradients. In CLIP-CIL, $d_\ell$ averages the three adapter
factors' mean absolute gradients on a single calibration batch.

With both score branches defined, Retain supplies the reserved slots and
Reallocate applies a global TopK to the remaining budget:
\begin{equation}
\mathcal P_t
=
\TopK_{i\notin\mathcal F_t}
\left(q_i,R-|\mathcal F_t|\right).
\label{eq:plastic-selection}
\end{equation}
The new active set is then
\begin{equation}
\mathcal S_t
=
\mathcal F_t\cup\mathcal P_t,
\qquad |\mathcal S_t|=R.
\label{eq:global-allocation}
\end{equation}
Retained directions occupy their slots before global competition, preventing
plastic allocation from displacing them while allowing all unreserved rank to
move across modules.

\subsection{Continual Training and Inference}
\label{sec:continual-training}

\method{} optimizes the standard task objective in Eq.~\eqref{eq:cl-objective} without auxiliary losses.
UCIT keeps retained directions frozen whenever active (Algorithm~\ref{alg:r3lora-stream}).
CLIP-CIL selects them after the first scoring epoch and masks their subsequent
gradients. After allocation, $\mathcal P_t$ receives training gradients and
directions outside $\mathcal S_t$ are masked.%
\appendixnote{ See \ref{app:allocator} for the implementation details.}

The pool stores $O(N)$ scores and masks for $N$ directions. At inference,
all inputs share $\mathcal S_T$ without task identity or adapter routing.
The masked update $\Delta\mathbf W(\mathbf m_T)$ can be merged directly
into the pretrained weights.

\FloatBarrier
\section{Experiments}
\label{sec:experiments}

We evaluate \method{} in two complementary settings for vision-language
continual learning: CLIP-based class-incremental learning (CLIP-CIL) and the
UCIT multimodal continual instruction-tuning benchmark. CLIP-CIL covers long
recognition streams with a shared label space, while UCIT spans heterogeneous
multimodal tasks and formats.

\newcommand{\clipmainresultstable}{%
\begin{table*}[!t]
\centering
\setlength{\tabcolsep}{3.5pt}
\renewcommand{\arraystretch}{1.00}
\begin{tabular}{@{}l*{12}{c}@{}}
\toprule
& \multicolumn{4}{c}{Aircraft}
& \multicolumn{4}{c}{CIFAR100}
& \multicolumn{4}{c}{Cars} \\
\cmidrule(lr){2-5}\cmidrule(lr){6-9}\cmidrule(lr){10-13}
Method & \multicolumn{2}{c}{B0 Inc10} & \multicolumn{2}{c}{B50 Inc10}
& \multicolumn{2}{c}{B0 Inc10} & \multicolumn{2}{c}{B50 Inc10}
& \multicolumn{2}{c}{B0 Inc10} & \multicolumn{2}{c}{B50 Inc10} \\
& $\bar{\mathcal A}$ & $\mathcal A_B$
& $\bar{\mathcal A}$ & $\mathcal A_B$
& $\bar{\mathcal A}$ & $\mathcal A_B$
& $\bar{\mathcal A}$ & $\mathcal A_B$
& $\bar{\mathcal A}$ & $\mathcal A_B$
& $\bar{\mathcal A}$ & $\mathcal A_B$ \\
\midrule
Finetune & 19.64 & 9.06 & 19.07 & 9.24 & 23.54 & 9.41 & 26.07 & 9.32 & 32.65 & 6.76 & 23.62 & 11.00 \\
SimpleCIL~\fulltabcite{zhou2023revisiting} & 59.06 & 47.94 & 52.86 & 47.94 & 84.15 & 76.65 & 80.21 & 76.65 & 92.09 & 86.95 & 89.04 & 86.95 \\
ZS-CLIP~\fulltabcite{radford2021learning} & 26.62 & 17.19 & 21.67 & 17.19 & 81.80 & 71.38 & 76.48 & 71.38 & 82.90 & 76.73 & 78.74 & 76.73 \\
CODA-Prompt~\fulltabcite{smith2023coda} & 43.66 & 42.03 & 49.69 & 45.33 & 78.14 & 70.86 & 78.25 & 72.72 & 85.25 & 85.94 & 89.15 & 86.90 \\
EASE~\fulltabcite{zhou2024ease} & 57.17 & 45.27 & 35.85 & 31.71 & 81.04 & 71.51 & 75.45 & 68.47 & 90.74 & 84.89 & 86.47 & 82.15 \\
SD-LoRA~\fulltabcite{wu2025sd} & 42.21 & 25.77 & 47.60 & 34.89 & 86.15 & 75.41 & 84.62 & 77.90 & 87.57 & 78.10 & 83.87 & 78.03 \\
CL-LoRA~\fulltabcite{he2025cllora} & 42.01 & 24.81 & 41.84 & 26.49 & 86.72 & 78.62 & 82.90 & 77.57 & 88.66 & 80.31 & 84.52 & 79.97 \\
BOFA~\fulltabcite{li2026bofa} & 70.83 & 60.34 & 66.13 & 61.39 & 86.01 & 79.11 & 83.08 & 79.44 & 94.26 & 90.18 & 92.13 & 90.62 \\
\midrule
\method{} & \textbf{70.85} & \textbf{60.40} & \textbf{66.36} & \textbf{61.60} & \textbf{87.96} & \textbf{80.82} & \textbf{84.99} & \textbf{81.38} & \textbf{94.41} & \textbf{90.55} & \textbf{92.16} & \textbf{90.79} \\
\toprule
& \multicolumn{4}{c}{ImageNet-R}
& \multicolumn{4}{c}{CUB}
& \multicolumn{4}{c}{UCF} \\
\cmidrule(lr){2-5}\cmidrule(lr){6-9}\cmidrule(lr){10-13}
Method & \multicolumn{2}{c}{B0 Inc20} & \multicolumn{2}{c}{B100 Inc20}
& \multicolumn{2}{c}{B0 Inc20} & \multicolumn{2}{c}{B100 Inc20}
& \multicolumn{2}{c}{B0 Inc10} & \multicolumn{2}{c}{B50 Inc10} \\
& $\bar{\mathcal A}$ & $\mathcal A_B$
& $\bar{\mathcal A}$ & $\mathcal A_B$
& $\bar{\mathcal A}$ & $\mathcal A_B$
& $\bar{\mathcal A}$ & $\mathcal A_B$
& $\bar{\mathcal A}$ & $\mathcal A_B$
& $\bar{\mathcal A}$ & $\mathcal A_B$ \\
\midrule
Finetune & 19.71 & 6.45 & 11.17 & 6.87 & 25.29 & 8.23 & 10.74 & 7.04 & 23.11 & 7.16 & 23.99 & 7.46 \\
SimpleCIL~\fulltabcite{zhou2023revisiting} & 81.13 & 74.55 & 76.92 & 74.55 & 83.83 & 77.52 & 79.77 & 77.52 & 90.41 & 85.79 & 88.08 & 85.79 \\
ZS-CLIP~\fulltabcite{radford2021learning} & 83.53 & 77.33 & 79.74 & 77.33 & 74.13 & 63.06 & 67.79 & 63.06 & 75.88 & 67.79 & 71.68 & 67.79 \\
CODA-Prompt~\fulltabcite{smith2023coda} & 78.25 & 72.17 & 79.19 & 74.70 & 78.63 & 71.76 & 78.55 & 73.11 & 85.80 & 81.81 & 88.36 & 83.52 \\
EASE~\fulltabcite{zhou2024ease} & 78.89 & 71.25 & 76.08 & 71.10 & 80.83 & 72.56 & 53.78 & 49.07 & 88.50 & 83.40 & 77.18 & 73.10 \\
SD-LoRA~\fulltabcite{wu2025sd} & 85.62 & 79.30 & 83.60 & 80.03 & 75.87 & 60.14 & 73.21 & 63.27 & 83.48 & 73.66 & 87.87 & 80.22 \\
CL-LoRA~\fulltabcite{he2025cllora} & 86.51 & 80.97 & 81.53 & 78.80 & 74.92 & 60.47 & 54.48 & 45.46 & 85.51 & 76.51 & 84.36 & 76.32 \\
BOFA~\fulltabcite{li2026bofa} & 84.60 & 78.80 & 81.56 & 79.08 & 86.68 & 80.58 & 83.18 & 80.79 & 93.19 & 88.78 & 92.58 & 89.50 \\
\midrule
\method{} & \textbf{87.72} & \textbf{82.48} & \textbf{84.14} & \textbf{82.02} & \textbf{86.70} & \textbf{80.75} & \textbf{83.27} & \textbf{81.04} & \textbf{93.39} & \textbf{89.35} & \textbf{92.61} & \textbf{89.66} \\
\toprule
& \multicolumn{4}{c}{SUN}
& \multicolumn{4}{c}{Food}
& \multicolumn{4}{c}{ObjectNet} \\
\cmidrule(lr){2-5}\cmidrule(lr){6-9}\cmidrule(lr){10-13}
Method & \multicolumn{2}{c}{B0 Inc30} & \multicolumn{2}{c}{B150 Inc30}
& \multicolumn{2}{c}{B0 Inc10} & \multicolumn{2}{c}{B50 Inc10}
& \multicolumn{2}{c}{B0 Inc20} & \multicolumn{2}{c}{B100 Inc20} \\
& $\bar{\mathcal A}$ & $\mathcal A_B$
& $\bar{\mathcal A}$ & $\mathcal A_B$
& $\bar{\mathcal A}$ & $\mathcal A_B$
& $\bar{\mathcal A}$ & $\mathcal A_B$
& $\bar{\mathcal A}$ & $\mathcal A_B$
& $\bar{\mathcal A}$ & $\mathcal A_B$ \\
\midrule
Finetune & 24.91 & 8.42 & 21.26 & 8.75 & 27.53 & 8.98 & 23.63 & 9.26 & 19.30 & 5.72 & 15.14 & 5.81 \\
SimpleCIL~\fulltabcite{zhou2023revisiting} & 82.15 & 75.60 & 78.64 & 75.60 & 87.89 & 81.70 & 84.78 & 81.70 & 52.06 & 40.13 & 45.11 & 40.13 \\
ZS-CLIP~\fulltabcite{radford2021learning} & 79.46 & 72.14 & 74.99 & 72.14 & 87.87 & 82.00 & 84.79 & 82.00 & 38.42 & 26.42 & 31.11 & 26.42 \\
CODA-Prompt~\fulltabcite{smith2023coda} & 77.46 & 69.59 & 77.08 & 71.38 & 74.23 & 65.63 & 75.59 & 68.13 & 55.41 & 43.36 & 54.12 & 45.34 \\
EASE~\fulltabcite{zhou2024ease} & 79.50 & 71.93 & 73.69 & 67.80 & 69.82 & 62.07 & 61.08 & 53.28 & 46.81 & 33.42 & 39.77 & 30.87 \\
SD-LoRA~\fulltabcite{wu2025sd} & 80.66 & 70.74 & 78.92 & 72.90 & 86.08 & 77.24 & 84.53 & 78.30 & 58.88 & 42.77 & 56.39 & 46.29 \\
CL-LoRA~\fulltabcite{he2025cllora} & 81.96 & 73.18 & 78.12 & 71.89 & 88.94 & 82.74 & 85.94 & 81.40 & 60.99 & 47.00 & 50.46 & 42.71 \\
BOFA~\fulltabcite{li2026bofa} & 84.39 & 77.60 & 81.32 & 77.91 & 88.14 & 82.08 & 85.95 & 82.86 & 59.19 & 46.98 & 51.86 & 46.79 \\
\midrule
\method{} & \textbf{84.90} & \textbf{78.49} & \textbf{81.51} & \textbf{78.48} & \textbf{89.53} & \textbf{84.00} & \textbf{86.92} & \textbf{84.12} & \textbf{61.13} & \textbf{49.40} & \textbf{56.41} & \textbf{51.40} \\
\bottomrule
\end{tabular}
\caption{Comparison of average incremental and final accuracy on
CLIP-CIL.  All methods are evaluated with the common CLIP backbone and
protocol.  The best results are shown in bold.}
\label{tab:clip-main}
\end{table*}
}

\newcommand{\ucitmainresultstable}{%
\begin{table*}[t]
\centering
\renewcommand{\arraystretch}{1.0}
\begin{tabular}{lccccccc}
\hline
\rowcolor{gray!20}
\textbf{Method} & ImageNet-R & ArxivQA & Vizcap & IconQA & CLEVR
& Flickr30k & Average \\
\hline\noalign{\vskip 1.2pt}
Zero-shot & 16.23 & 54.40 & 38.52 & 20.37 & 20.30 & 42.10 & 31.99 \\
\rowcolor{gray!10}
FT-LoRA & 69.73 & 78.07 & 42.96 & 67.60 & 51.23 & \textbf{58.55} & 61.36 \\
AdaLoRA (Seq.)~\citep{zhang2023adalora} & 23.40 & 88.80 & 44.41 & 63.17 & 52.27 & 57.35 & 54.90 \\
\rowcolor{gray!10}
MoE-LoRA~\citep{chen2024coin} & 65.27 & 77.40 & 42.73 & 67.13 & 53.13 & 58.51 & 60.70 \\
Replay-LoRA & 73.57 & 81.70 & 46.82 & 66.80 & 56.13 & 58.03 & 63.84 \\
\rowcolor{gray!10}
CL-MoE~\citep{huai2025cl} & 68.00 & 76.83 & 43.44 & 70.73 & 54.13 & 58.53 & 61.94 \\
HiDe-LLaVA~\citep{guo2025hide} & 80.50 & 89.83 & 48.78 & 62.90 & 47.97 & 55.15 & 64.19 \\
\rowcolor{gray!10}
ModalPrompt~\citep{zeng2025modalprompt} & 81.50 & \textbf{90.62} & \textbf{50.17} & 62.34 & 51.41 & 57.09 & 65.52 \\
\arrayrulecolor{gray!60}\hline
\arrayrulecolor{black}
\textbf{\method{}} & \textbf{85.23} & 87.63 & 45.48 & \textbf{74.07} & \textbf{62.10} & 57.27 & \textbf{68.63} \\
\hline
\end{tabular}
\caption{Final performance on the UCIT benchmark.  Average denotes the
mean over the six task scores.  The best results are shown in bold.}
\label{tab:ucit}
\end{table*}
}

\clipmainresultstable
\ucitmainresultstable

\begin{table*}[t]
\begin{minipage}[t]{0.48\textwidth}
\centering
\small
\renewcommand{\arraystretch}{1.00}
\setlength{\tabcolsep}{2pt}
\begin{tabular}[t]{@{}>{\centering\arraybackslash}p{0.32\linewidth}
>{\centering\arraybackslash}p{0.32\linewidth}
*{2}{>{\centering\arraybackslash}p{0.15\linewidth}}@{}}
\toprule
\vphantom{\begin{tabular}{@{}c@{}}\strut\\\cmidrule{1-1}$\bar{\mathcal A}_B$\end{tabular}}%
\textbf{Variant} & \mbox{\textbf{Trajectory Avg.}\,$\uparrow$}
& \textbf{Avg.}\,$\uparrow$
& $\boldsymbol{F}\,{\downarrow}$ \\
\midrule
Fixed LoRA & 69.76 & 62.36 & 17.17 \\
w/o Retaining & 69.94 & 63.46 & 15.76 \\
w/o Reallocation & 71.58 & 67.92 & 8.99 \\
w/o Reactivation & 71.49 & 67.65 & 8.98 \\
\midrule
\textbf{Full \method{}} & \textbf{71.89} & \textbf{68.63}
& \textbf{7.73} \\
\bottomrule
\end{tabular}
\caption{UCIT ablations on trajectory and final averages and
peak-to-final forgetting. The best results are shown in bold.%
\appendixnote{ Table~\ref{tab:ucit-ablation-full} reports the final per-task scores.}}
\label{tab:ablations}
\end{minipage}
\hfill
\begin{minipage}[t]{0.48\textwidth}
\centering
\small
\renewcommand{\arraystretch}{1.00}
\setlength{\tabcolsep}{2pt}
\begin{tabular}[t]{@{}>{\centering\arraybackslash}p{0.34\linewidth}
*{4}{>{\centering\arraybackslash}p{0.145\linewidth}}@{}}
\toprule
\smash{\raisebox{-0.75\baselineskip}{\textbf{Variant}}}
& \multicolumn{2}{c}{\textbf{CIFAR100}}
& \multicolumn{2}{c}{\textbf{ImageNet-R}} \\
\cmidrule(lr){2-3}\cmidrule(l){4-5}
& $\bar{\mathcal A}\,{\uparrow}$ & $\mathcal A_B\,{\uparrow}$
& $\bar{\mathcal A}\,{\uparrow}$ & $\mathcal A_B\,{\uparrow}$ \\
\midrule
Fixed LoRA
& 83.75 & 73.96 & 86.97 & 81.13 \\
w/o Retaining
& 83.49 & 73.75 & 87.06 & 81.13 \\
w/o Reallocation
& 87.16 & 79.10 & 87.46 & 82.23 \\
w/o Reactivation
& 87.04 & 79.12 & 87.39 & 82.22 \\
\midrule
\textbf{Full \method{}}
& \textbf{87.96} & \textbf{80.82}
& \textbf{87.72} & \textbf{82.48} \\
\bottomrule
\end{tabular}
\caption{CLIP-CIL ablations on CIFAR100 B0/Inc10 and ImageNet-R
B0/Inc20. Variants share the pool, rank budget, and training setup.
The best results are shown in bold.}
\label{tab:clip-ablation}
\end{minipage}
\end{table*}

\subsection{Experimental Setup}
\label{sec:exp-setup}

\paragraph{CLIP-CIL datasets and protocol.}
Following BOFA~\citep{li2026bofa}, we evaluate on nine datasets that
exhibit domain shift from CLIP's pretraining distribution: CIFAR100
\citep{krizhevsky2009learning}, CUB200 \citep{WahCUB2002011},
ObjectNet \citep{barbu2019objectnet}, ImageNet-R
\citep{hendrycks2021many}, FGVCAircraft \citep{maji2013fine},
StanfordCars \citep{krause20133d}, Food101 \citep{bossard2014food},
SUN397 \citep{xiao2010sun}, and UCF101 \citep{soomro2012ucf101}.
We sample 100 classes from CIFAR100, Aircraft, Cars, Food101, and
UCF101; 200 from CUB200, ObjectNet, and ImageNet-R; and 300 from
SUN397.  We adopt the B$m$/Inc$n$ protocol, where the initial stage
contains $m$ classes and each subsequent stage introduces $n$ classes;
B0/Inc$n$ begins directly with an $n$-class stage.  The class order is
shuffled with seed 1993 (Table~\ref{tab:clip-main}).  At each stage, the
model is evaluated over all observed classes without task identity, and
no exemplars are retained.

\paragraph{UCIT benchmark and protocol.}
We use the six-task UCIT benchmark \citep{guo2025hide}, whose fixed task
order is ImageNet-R, ArxivQA \citep{li2024multimodal}, VizWiz-Caption
(Vizcap) \citep{gurari2020}, IconQA \citep{lu2021iconqa}, CLEVR-Math
(CLEVR) \citep{lindstrom2022clevr}, and Flickr30k
\citep{plummer2015flickr30k}.  We use the benchmark task-specific evaluators.

\paragraph{Evaluation metrics.}
Let $\mathcal A_b$ denote CLIP-CIL top-1 accuracy after stage $b$ in a
stream of $B$ stages.  We report final accuracy $\mathcal A_B$ and
average incremental accuracy
$\bar{\mathcal A}=B^{-1}\sum_{b=1}^{B}\mathcal A_b$.
For UCIT, let $\mathcal A_{s,t}$ denote performance on task $s$ after
learning through task $t$.  The per-task final values $\mathcal A_{s,T}$
are reported in Table~\ref{tab:ucit}.  Following
HiDe-LLaVA~\citep{guo2025hide}, we report the final average
$\bar{\mathcal A}_{\mathrm{final}}=T^{-1}\sum_{s=1}^{T}\mathcal A_{s,T}$
and the trajectory average
$\bar{\mathcal A}_{\mathrm{traj}}=T^{-1}\sum_{s=1}^{T}(T-s+1)^{-1}
\sum_{t=s}^{T}\mathcal A_{s,t}$.  The latter first averages each task from
its introduction through the final stage and then averages across tasks.

Peak-to-final forgetting is
\begin{equation}
F
=\frac{1}{T-1}\sum_{s=1}^{T-1}
\left(\max_{s\leq u\leq T}\mathcal A_{s,u}-\mathcal A_{s,T}\right).
\label{eq:ucit-forgetting}
\end{equation}
The last task is excluded from $F$ because it has no subsequent training
stage.

\paragraph{Compared methods.}
For CLIP-CIL, we use local evaluations for Finetune, frozen ZS-CLIP
\citep{radford2021learning}, SimpleCIL \citep{zhou2023revisiting},
CODA-Prompt \citep{smith2023coda}, EASE \citep{zhou2024ease}, and CL-LoRA
\citep{he2025cllora}. Table~\ref{tab:clip-main} also includes SD-LoRA
\citep{wu2025sd} and BOFA \citep{li2026bofa} under the same protocol.
For UCIT, we evaluate Zero-shot, FT-LoRA, AdaLoRA (Seq.)
\citep{zhang2023adalora}, Replay-LoRA, MoE-LoRA \citep{chen2024coin}, and
CL-MoE \citep{huai2025cl} locally. FT-LoRA sequentially updates one adapter,
while Replay-LoRA adds a fixed episodic buffer. Table~\ref{tab:ucit} also
includes HiDe-LLaVA \citep{guo2025hide} and ModalPrompt \citep{zeng2025modalprompt}.

\paragraph{Training details.}
Within each benchmark, \method{} and Fixed LoRA match the candidate pool
and active rank. Parameter counts can differ with module widths.

\noindent\emph{CLIP-CIL.} Our protocol uses LAION-400M-pretrained CLIP
ViT-B/16 \citep{radford2021learning} with budget $R=192$.
The pool has 576 candidate directions across 96 attention and MLP projections
in the visual and text encoders. Without storing raw examples, \method{}
and Fixed LoRA share a pipeline that samples past-class features from stored
class statistics and reranks classifier predictions at inference.
We use AdamW with batch size 64 and zero weight decay. Learning rates and
epochs vary by dataset. CIFAR100 B0/Inc10 and ImageNet-R B0/Inc20 train for
five epochs per task and allocate after the first. Their learning rates are
$3\times10^{-5}$ and $1.75\times10^{-5}$, respectively.%
\appendixnote{ Table~\ref{tab:clip-optim} gives learning rates and epoch counts
for all protocols.}

\noindent\emph{UCIT.} We train LLaVA-v1.5-7B \citep{liu2024llava}
with CLIP-L/14-336 for one epoch per task, with a batch of four per GPU
(16 total on four NVIDIA RTX A6000s), learning rate $2\times10^{-4}$,
a warm-up ratio of 0.03, and cosine decay. Allocation uses the first
10\% of optimizer steps and selects $R=768$ of $N=1{,}808$ candidate
directions. AdaLoRA (Seq.)
shares the target modules, candidate-pool size, and final active-rank budget
and uses its native within-task allocation schedule.

\begin{figure*}[t]
\centering
\includegraphics[width=\textwidth]{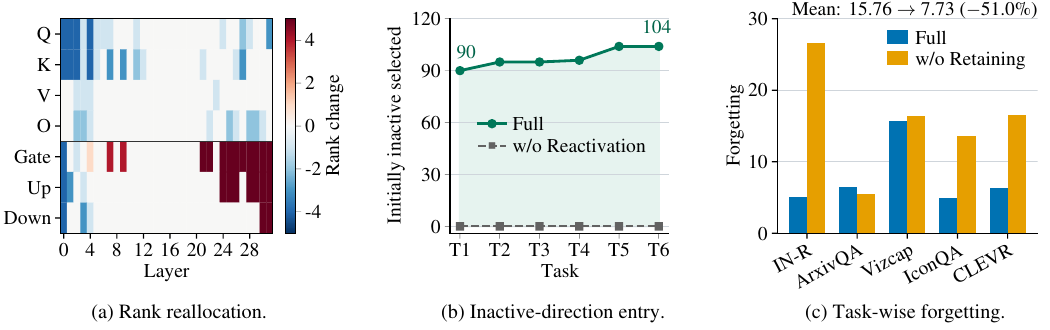}
\caption{Mechanism evidence on UCIT.
(a) Per-transformer-module active-rank difference between Full
\method{} and w/o Reallocation at the final checkpoint; positive values
indicate additional rank assigned under global competition.
(b) Number of active directions selected from the common initially
inactive pool after each task.
(c) Per-task peak-to-final forgetting with and without Retaining.}
\label{fig:mechanism_evidence}
\end{figure*}

\subsection{Benchmark Comparison}
\label{sec:benchmark-comparison}

\paragraph{CLIP-CIL.}
Table~\ref{tab:clip-main} covers nine datasets and two initial-class settings%
\appendixnote{, with old- and new-class accuracies in Table~\ref{tab:clip-configs-supp}}.
\method{} ranks first on both $\bar{\mathcal A}$ and $\mathcal A_B$
in all 18 comparisons reported in Table~\ref{tab:clip-main}.
The largest final-accuracy gains over the strongest baseline occur on
ObjectNet, at 2.40 points for B0/Inc20 and 4.61 for B100/Inc20. On ImageNet-R
the gains are 1.51 and 1.99 points.
Both benchmarks emphasize large visual shifts through
atypical viewpoints, backgrounds, or renditions, suggesting that flexible
rank placement is especially useful as representation demands change.

\paragraph{Multimodal continual instruction tuning.}
Final-stage results on all six UCIT tasks are reported in
Table~\ref{tab:ucit}.  \method{} achieves the highest final average of
68.63, 3.11 points above the strongest baseline in Table~\ref{tab:ucit}. AdaLoRA (Seq.)
obtains a final average of 54.90, indicating that task-local adaptive rank
allocation alone does not provide sufficient cross-task retention.  \method{}
also leads on ImageNet-R, IconQA, and CLEVR by 3.73, 3.34, and 5.97 points,
respectively, over the strongest baseline on each task.  ModalPrompt remains
strongest on ArxivQA and Vizcap, while FT-LoRA leads on the final task, Flickr30k. Overall,
\method{}'s aggregate advantage is driven primarily by visual-recognition and
compositional-reasoning tasks.

\newcommand{\efficiencyanalysis}{%
Stored adaptation parameters and final-checkpoint inference efficiency on
an NVIDIA RTX A6000 are summarized in Table~\ref{tab:ucit-efficiency}.
At the final checkpoint, \method{} stores 20.10M adaptation parameters,
72.6\% fewer than MoE-LoRA and HiDe-LLaVA and 83.2\% fewer than
ModalPrompt.  Each method uses its most efficient applicable inference
configuration, including weight merging or component caching when supported.
The final \method{} update is merged into the backbone, achieving
33.858 tokens/s---$3.36\times$, $2.51\times$, and
$1.15\times$ the respective baseline rates.  We compare token throughput because output lengths vary.
On CIFAR100, \method{} and Fixed LoRA store the same 1.475M adapter parameters
with comparable batch-one latency (58.66 vs.\ 57.91\,ms on an RTX 4090 under
the shared reranking pipeline), confirming negligible inference overhead in
this setting. Overall, the shared adapter substantially reduces UCIT storage
while maintaining efficient merged inference.
}

\subsection{Ablations and Efficiency}
\label{sec:mechanism-ablations}

\afterpage{%
\begin{table}[!t]
\centering
\small
\setlength{\tabcolsep}{1.0pt}
\renewcommand{\arraystretch}{1.08}
\begin{tabular*}{\columnwidth}{@{\extracolsep{\fill}}lcccc@{}}
\toprule
\textbf{Method} & \textbf{Params. (M)} & \textbf{Samples/s}
& \textbf{Tokens/s} & \textbf{Latency (ms)} \\
\midrule
\method{} & \textbf{20.10} & 2.666 & \textbf{33.858} & 375.1 \\
MoE-LoRA & 73.29 & 0.888 & 10.086 & 1126.4 \\
HiDe-LLaVA & 73.29 & 1.027 & 13.488 & 973.6 \\
ModalPrompt & 119.81 & \textbf{2.858} & 29.384 & \textbf{349.9} \\
\bottomrule
\end{tabular*}
\caption{UCIT storage and inference on one NVIDIA RTX A6000.
Fewer parameters, lower latency, and higher throughput are better.
The best results are shown in bold.}
\label{tab:ucit-efficiency}
\end{table}
}

Tables~\ref{tab:ablations} and~\ref{tab:clip-ablation} examine the contributions
of Retaining, Reallocation, and Reactivation on UCIT and CLIP-CIL under the
same candidate pool, active-rank budget, and task order within each benchmark.
Fixed LoRA preserves the initial active set throughout training, while
\emph{w/o Retaining} disables historical reservation (and in CLIP-CIL also
excludes $h_i$ from the allocation score). \emph{w/o Reallocation} fixes each
module's active rank while allowing within-module replacement, and
\emph{w/o Reactivation} prevents inactive directions from entering the active
set. Under a fixed active-rank budget, reallocation and inactive-direction
entry are inherently coupled, since changing the active set admits inactive directions.

Relative to Fixed LoRA, Full \method{} gains 6.27 points in UCIT final average,
cuts forgetting by 9.44, and gains 2.48/4.11 in mean CLIP-CIL
$\bar{\mathcal A}/\mathcal A_B$ across both protocols.

Retaining provides the main stability gain.  Removing it increases UCIT
forgetting from 7.73 to 15.76 and decreases the CLIP-CIL mean
$\bar{\mathcal A}/\mathcal A_B$ by 2.56/4.21 points.  Reallocation and
Reactivation support plasticity under the fixed budget: disabling
Reallocation lowers the UCIT final average by 0.71 points and the CLIP-CIL
mean final accuracy by 0.99 points, while disabling Reactivation produces
corresponding decreases of 0.98 and 0.98 points.

\paragraph{Mechanism evidence.}
The similar aggregate drops from disabling Reallocation and Reactivation
arise from different state transitions.  Figure~\ref{fig:mechanism_evidence}
separately measures cross-module rank movement and inactive-direction entry,
alongside the forgetting reduction from Retaining.

\noindent\emph{Cross-module reallocation.} Relative to w/o Reallocation,
global competition changes the final active rank of 69 Transformer modules and
the two projector modules, affecting 71 of 226 modules overall.  It moves 78
rank slots from attention modules and five from the projectors to MLP modules
while preserving the global budget.

\noindent\emph{Inactive-direction entry.} w/o Reactivation
selects no initially inactive directions. By the final UCIT task,
Full \method{} uses 104 such directions (13.5\% of 768), including 14 first
selected after the initial allocation. On CIFAR100 B0/Inc10, we compare re-entry rules across three paired training
seeds. Mean final accuracy is 80.50 for module-conditioned entry, 79.45 for
history-only entry, and 79.86 for count-matched random entry.

\noindent\emph{Historical retention.} Retaining reduces mean peak-to-final
forgetting by 51.0\%, from 15.76 to 7.73, with the largest reductions on
ImageNet-R, IconQA, and CLEVR.%
\appendixnote{ \ref{app:additional-experiments} compares \method{} with BOFA
over five paired seeds, examines sensitivity to allocator settings and task
order, and tests online retention when the horizon is unknown. It also
reports results on Qwen2.5-VL-7B.}

\paragraph{Storage and inference efficiency.}

\efficiencyanalysis

\FloatBarrier

\section{Conclusion}

We introduced \method{}, which treats individual LoRA rank directions as
persistent temporal resources under a fixed global active-rank budget.
Direction-level allocation improves continual adaptation across both recognition
and multimodal instruction-tuning streams. Component ablations show that
historical retention reduces forgetting, while cross-module reallocation and
inactive-direction entry support plasticity within the same active budget.
On UCIT, the shared adapter also reduces adaptation storage and supports
efficient merged inference without task-dependent routing.

\section*{Acknowledgments}

This work was partially supported by NSFC (U23A20382), the Fundamental
and Interdisciplinary Disciplines Breakthrough Plan of the Ministry of
Education of China (No.~JYB2025XDXM118), and the Fundamental Research
Funds for the Central Universities (2026300271).

\bibliography{references}

\clearpage
\setlength{\textwidth}{5.9in}
\setlength{\oddsidemargin}{\dimexpr(\paperwidth-\textwidth)/2-1in\relax}
\setlength{\evensidemargin}{\oddsidemargin}
\setlength{\topmargin}{0pt}
\setlength{\footskip}{26pt}
\onecolumn
\pagestyle{plain}
\raggedbottom
\appendix
\renewcommand{\thesection}{Appendix~\Alph{section}}
\renewcommand{\thesubsection}{\Alph{section}.\arabic{subsection}}
\counterwithin*{equation}{section}
\counterwithin*{table}{section}
\renewcommand{\theequation}{\Alph{section}\arabic{equation}}
\renewcommand{\thetable}{\Alph{section}\arabic{table}}

\makeatletter
\renewcommand{\section}{\@startsection{section}{1}{\z@}%
  {-12pt plus -2pt minus -1pt}{5pt}{\Large\bfseries\raggedright}}
\renewcommand{\subsection}{\@startsection{subsection}{2}{\z@}%
  {-10pt plus -2pt minus -1pt}{3pt}{\large\bfseries\raggedright}}
\renewcommand{\paragraph}{\@startsection{paragraph}{4}{\z@}%
  {-2pt}{-0.6em}{\bfseries}}
\newcommand{\datasetpair}[1]{%
  \raisebox{\dimexpr(\ht\@arstrutbox+\dp\@arstrutbox)/2\relax}[0pt][0pt]{#1}%
}
\makeatother
\newcommand{\appheading}[1]{%
  \refstepcounter{section}%
  \section*{\Alph{section}\quad #1}%
}
\setlength{\parindent}{0pt}
\hyphenpenalty=500
\finalhyphendemerits=100000
\setlength{\parskip}{4pt plus 1pt minus 1pt}
\fontsize{10}{12.5}\selectfont
\setlength{\jot}{7pt}
\setlength{\abovedisplayskip}{10pt plus 2pt minus 1pt}
\setlength{\belowdisplayskip}{10pt plus 2pt minus 1pt}
\setlength{\abovedisplayshortskip}{7pt plus 1pt}
\setlength{\belowdisplayshortskip}{7pt plus 1pt}

\newcolumntype{L}[1]{>{\hspace*{4pt}}W{l}{#1\linewidth}}
\newcolumntype{C}[1]{W{c}{#1\linewidth}}
\newcommand{\appshade}{\rowcolor{black!5}}
\captionsetup[table]{position=top,labelfont=bf,font=small,skip=6pt,
  justification=justified,singlelinecheck=false}
\newenvironment{appTable}[1][1.10]{%
  \par\medskip\noindent\begin{minipage}{\linewidth}
  \centering\normalsize
  \setlength{\tabcolsep}{0pt}%
  \setlength{\aboverulesep}{1.5pt}%
  \setlength{\belowrulesep}{1.8pt}%
  \renewcommand{\arraystretch}{#1}%
}{%
  \end{minipage}\par\smallskip
}

\section*{\centering\LARGE Appendix}

\textbf{\ref{app:allocator}} describes how \method{} selects and updates rank-one
directions and gives the training settings for CLIP-CIL and UCIT.

\textbf{\ref{app:additional-experiments}} reports detailed benchmark results and
examines retention, inactive entry, training seeds, task order, stream length, and
the choice of backbone.

\appheading{Allocator Details}
\label{app:allocator}

The pool contains $N$ directions indexed by $i=(\ell,k)$, where $\ell(i)$
is the host module. Task $t$ starts with active set $\mathcal S_{t-1}$
and historical scores $h_i^{t-1}$. We denote its retained set by
$\mathcal F_t$ and its current-task scores by $s_i^t$.

\subsection{Retention Schedule}

For a stream specified with $T$ tasks, the retained fraction and count are
\begin{equation}
\begin{aligned}
p_t
&=
p_{\min}+(p_{\max}-p_{\min})
\frac{t-1}{\max(T-1,1)},\\
K_t
&=
\min\left\{
\Round(p_tR),
\sum_{i=1}^{N}\Ind[h_i^{t-1}>0]
\right\}.
\end{aligned}
\label{eq:supp-retention}
\end{equation}
Equation~\eqref{eq:compact-retain} selects the $K_t$ largest positive
historical scores $h_i^{t-1}$.  We use $p_{\max}<1$ so that the active budget
retains a trainable portion throughout the stream.  Since $h^0=0$, the
retained set is empty for the first task.

\subsection{Current-Task Sensitivity}

For $i=(\ell,k)$, let
\begin{equation}
\mathcal V_i
=
\left\{
\mathbf a_{\ell k},\ g_{\ell k},\ \mathbf b_{\ell k}
\right\}
\label{eq:supp-groups}
\end{equation}
contain the input factor, scalar gate, and output factor. In distributed
UCIT training, each worker accumulates signed parameter--gradient products
over its microbatches $\mathcal B_u$ at optimizer step $u$. For group
$v\in\mathcal V_i$, the
synchronized product and instantaneous sensitivity signal are
\begin{align}
z_{i,v}^{t,u}
&=
\operatorname{AllReduceMean}
\left[
\sum_{b\in\mathcal B_u}
v\odot\nabla_v\mathcal L_t^{(b)}
\right],
\label{eq:supp-signed-product}\\
\delta_i^{t,u}
&=
\frac{m_i^{t,u}}{3}
\sum_{v\in\mathcal V_i}
\Mean\left|z_{i,v}^{t,u}\right|.
\label{eq:supp-step-sensitivity}
\end{align}
Group-wise means balance the vector and scalar contributions across
their different dimensionalities.  The
mask is $m_i^{t-1}$ during the scoring phase and $m_i^t$ after
allocation.  Equation~\eqref{eq:supp-step-sensitivity} computes
direction-specific sensitivity signals for entering-active directions.
Section~\ref{app:demand} gives the scores for inactive directions.
For a retained direction that is active at task entry, we record the
signed products before suppressing its gradient.

The current-task score is reset at the beginning of every task and updated as
\begin{equation}
s_i^{t,u}
=
\beta s_i^{t,u-1}
+(1-\beta)\delta_i^{t,u},
\qquad
s_i^{t,0}=0.
\label{eq:supp-ema}
\end{equation}
If task $t$ contains $U_t$ optimizer steps, UCIT allocates after
$u_{\mathrm{sc}}=\max\{1,\Round(0.1U_t)\}$ steps and uses
$s_i^t=s_i^{t,u_{\mathrm{sc}}}$.  The EMA continues after allocation.
$s_{i,\mathrm{end}}^t=s_i^{t,U_t}$ is used for history consolidation.

\clearpage
\subsection{Module Demand and Re-entry}
\label{app:demand}

\paragraph{Module demand.}
For step $u$, let $\mathcal J_\ell^{t,u}$ contain the directions
$i\in\mathcal S_{t-1}$ with $\ell(i)=\ell$ and $\delta_i^{t,u}>0$.
UCIT averages their instantaneous sensitivities within each module and
then over the last $B_G$ scoring steps ($B_G=1$ in~our~experiments).
\begin{equation}
d_\ell^t =
\frac{1}{B_G}
\sum_{u=u_{\mathrm{sc}}-B_G+1}^{u_{\mathrm{sc}}}
\frac{\displaystyle\sum_{i\in\mathcal J_\ell^{t,u}}\delta_i^{t,u}}
     {\max\{1,|\mathcal J_\ell^{t,u}|\}} .
\label{eq:supp-module-demand}
\end{equation}
An empty set contributes zero. If all modules yield zero, UCIT uses mean
absolute adapter gradients. \mbox{CLIP-CIL} computes $d_\ell^t$ directly from
the mean absolute gradients of the three adapter factors on \mbox{one calibration batch.}

\paragraph{Global and local scores.}
We use the EMA scores for both statistics. Let
$\mathcal I_{\mathrm{all}}^t=\{i\in\mathcal S_{t-1}:s_i^t>0\}$ and
$\mathcal I_\ell^t=\{i\in\mathcal I_{\mathrm{all}}^t:\ell(i)=\ell\}$.
The global mean is zero if no score is positive.
\begin{equation}
\bar s_{\mathrm{all}}^t =
\frac{\displaystyle\sum_{i\in\mathcal I_{\mathrm{all}}^t}s_i^t}
     {\max\{1,|\mathcal I_{\mathrm{all}}^t|\}} .
\label{eq:supp-global-mean}
\end{equation}
A module with no positive scores uses the global mean.
\begin{equation}
\bar s_\ell^t =
\begin{cases}
\displaystyle\frac{1}{|\mathcal I_\ell^t|}
  \sum_{i\in\mathcal I_\ell^t} s_i^t,
  & \mathcal I_\ell^t\neq\varnothing,\\[6pt]
\bar s_{\mathrm{all}}^t, & \text{otherwise}.
\end{cases}
\label{eq:supp-local-mean}
\end{equation}

\paragraph{Allocation.}
For an unreserved direction in $\mathcal S_{t-1}$, we set
$q_i^t=s_i^t+h_i^{t-1}$. Both terms measure parameter--gradient
sensitivity and receive equal weight. For an unreserved direction
$i\notin\mathcal S_{t-1}$, we set
\begin{equation}
q_i^t=\max\!\left\{h_i^{t-1},
\rho\max(\bar s_{\mathrm{all}}^t,\bar s_{\ell(i)}^t)\right\}
+\lambda d_{\ell(i)}^t .
\label{eq:supp-reentry-score}
\end{equation}
Here $\lambda$ controls the contribution of recent module demand.

\subsection{Initialization and History}

We construct $\mathcal S_0$ by cycling through the modules in order,
selecting the next direction in each until $R$ are active. This
initialization uses no task data. After task $t$, we update the
history of every direction using
\begin{equation}
h_i^t=\max\!\left\{h_i^{t-1},\Ind[i\in\mathcal S_t]s_{i,\mathrm{end}}^t\right\}.
\label{eq:supp-history}
\end{equation}

\subsection{Storage and Inference}

The adapter stores $N$ persistent directions and $O(N)$ mask and score
metadata. Neither grows with the number of tasks. Sensitivity estimation
reuses ordinary backward passes. A bounded heap implements global
selection in $O(N\log R)$ time per task.

Inference uses one shared adapter without task identity or routing.
Table~\ref{tab:ucit-efficiency} measures UCIT \mbox{inference} after merging
the adapter. CLIP-CIL stores class statistics for classification and
reranking separately \mbox{from the adapter.}

\clearpage
\fontsize{10}{12}\selectfont
\subsection{Training Settings}
\label{app:settings}

\paragraph{Initialization.}
We initialize $\mathbf A_\ell$ with Kaiming uniform and set every entry
of $\mathbf g_\ell$ to one. UCIT initializes $\mathbf B_\ell$ to zero.
CLIP-CIL samples its entries from a zero-mean normal distribution with
standard deviation 0.01.

\paragraph{CLIP-CIL.}
We use CLIP ViT-B/16 with 12 blocks in each of the visual and text
encoders. We adapt the joint QKV input projection, the attention output projection, and the two MLP
projections in each block. The 96 modules have six candidates each
($N=576$, $\alpha_\ell=6$), with zero LoRA dropout. The specified
active-rank budget is $R=192$.

The CIFAR100 B0/Inc10 and ImageNet-R B0/Inc20 reference runs use
$\beta=0.9$, $p_{\min}=0.25$, $p_{\max}=0.75$, $\rho=0.05$, and
$\lambda=0.01$. The benchmark sweeps varied the optimizer and allocator
settings by protocol. Table~\ref{tab:clip-optim} lists the learning rates
and training durations.

After one scoring epoch, we select retained directions by historical
score and suppress their subsequent gradients. Optimizer momentum can
still move these directions. The classifier samples features around
stored means of earlier classes during training and reranks predictions
at inference.

\begin{appTable}[1.14]
\captionof{table}{CLIP-CIL learning rates and epochs per task. All runs use AdamW,
batch size 64, and zero weight decay. On Aircraft, the four B0 rates
(0.025, 0.0375, 0.05, 0.075) and both base-first rates match the
results in Table~\ref{tab:clip-configs-supp}.}
\label{tab:clip-optim}
\begin{tabular}{L{.193}C{.195}C{.117}C{.195}C{.117}}
\toprule
& \multicolumn{2}{c}{\textbf{B0}}
& \multicolumn{2}{c}{\textbf{Base-first}} \\
\cmidrule(lr){2-3}\cmidrule(lr){4-5}
\textbf{Dataset} & \textbf{LR} ($10^{-5}$) & \textbf{Epochs}
& \textbf{LR} ($10^{-5}$) & \textbf{Epochs}\\
\midrule
Aircraft   & $0.025$--$0.075$ & 5 & $0.275$, $0.325$ & 5 \\
\appshade CIFAR100   & $3$              & 5 & $1.5$            & 6 \\
Cars       & $1.25$           & 5 & $2$              & 5 \\
\appshade ImageNet-R & $1.75$           & 5 & $1$              & 5 \\
CUB200     & $0.625$          & 5 & $1$              & 5 \\
\appshade UCF101     & $1.75$           & 6 & $0.775$          & 5 \\
SUN397     & $0.15$           & 5 & $0.18$           & 5 \\
\appshade Food101    & $0.08$           & 4 & $0.0625$         & 5 \\
ObjectNet  & $1.75$           & 5 & $1.25$           & 5 \\
\bottomrule
\end{tabular}
\end{appTable}

\paragraph{UCIT.}
We train LLaVA-v1.5-7B with the CLIP-L/14-336 vision encoder for
one epoch per task. We adapt the Q/K/V/O attention projections and the gate/up/down MLP
projections in all 32 language-model layers, plus two multimodal
projector layers. Each of the 226 modules has eight candidates,
giving $N=1{,}808$. We set $\alpha_\ell=16$. The initial mask assigns three
directions to every module and one additional direction to each of the
first 90, giving $R=226\times3+90=768$.

We use $p_{\min}=0.125$, $p_{\max}=0.75$, $\beta=0.9$, $\rho=0.05$,
$\lambda=0.005$, and LoRA dropout 0.05. Training uses four RTX A6000
GPUs, four examples per GPU, one gradient-accumulation step, DeepSpeed
ZeRO-2, and seed~42. The base learning rate is $2\times10^{-4}$, with
$2\times10^{-5}$ for the multimodal projector. Both follow a cosine decay schedule
with a warm-up ratio of 0.03.

\subsection{Distributed UCIT Training}

UCIT reserves directions before the first update on each task. An
inactive direction selected for retention remains masked during scoring
and becomes active at allocation. For an active retained direction,
a backward hook records sensitivity before zeroing the gradients of
its $\mathbf A$ column, $\mathbf B$ row, and scalar gate. To prevent
momentum or decoupled weight decay from changing these parameters,
we save their values before each optimizer step and restore~them~afterward.

At each step, we average signed products across workers before taking
absolute values in Eqs.~\eqref{eq:supp-signed-product}
and~\eqref{eq:supp-step-sensitivity}. Once per task, rank~0 performs
global selection over the flattened scores and broadcasts the active
and \mbox{retained masks} to all workers.

\clearpage
\appheading{Additional Experiments}
\label{app:additional-experiments}

\subsection{Full Benchmark Results}
\label{app:full-results}

\paragraph{CLIP-CIL.}
Table~\ref{tab:clip-configs-supp} separates accuracy on earlier classes
from accuracy on the classes introduced at the final stage for all 18
protocols in Table~\ref{tab:clip-main}. We compute $H$ as the harmonic
mean of the two group accuracies. This gives both groups equal weight
even when the final stage introduces few classes.

\begin{appTable}[1.27]
\captionof{table}{CLIP-CIL results for \method{}. We report incremental and
final accuracy, final-stage accuracy on old and new classes, and their
harmonic mean $H$.}
\label{tab:clip-configs-supp}
\begin{tabular}{L{.179}L{.166}*{5}{C{.131}}}
\toprule
\multicolumn{2}{c}{\textbf{Protocol}} &
\multicolumn{2}{c}{\textbf{Overall accuracy}} &
\multicolumn{3}{c}{\textbf{Final-stage breakdown}}\\
\cmidrule(lr){1-2}\cmidrule(lr){3-4}\cmidrule(lr){5-7}
\textbf{Dataset} & \textbf{Split}
& \textbf{Avg.} $\boldsymbol{\bar{\mathcal A}}\,{\uparrow}$
& \textbf{Final} $\boldsymbol{\mathcal A_B}\,{\uparrow}$
& \textbf{Old}\,$\uparrow$ & \textbf{New}\,$\uparrow$ & $\boldsymbol H\,{\uparrow}$ \\
\midrule
                                    & B0/Inc10   & 70.85 & 60.40 & 58.48 & 77.71 & 66.74 \\
\datasetpair{Aircraft}              & B50/Inc10  & 66.36 & 61.60 & 59.75 & 78.31 & 67.78 \\
\appshade                           & B0/Inc10   & 87.96 & 80.82 & 80.99 & 79.30 & 80.14 \\
\appshade \datasetpair{CIFAR100}    & B50/Inc10  & 84.99 & 81.38 & 81.44 & 80.80 & 81.12 \\
                                    & B0/Inc10   & 94.41 & 90.55 & 90.59 & 90.12 & 90.35 \\
\datasetpair{Cars}                  & B50/Inc10  & 92.16 & 90.79 & 90.84 & 90.37 & 90.60 \\
\appshade                           & B0/Inc20   & 87.72 & 82.48 & 82.42 & 83.07 & 82.74 \\
\appshade \datasetpair{ImageNet-R}  & B100/Inc20 & 84.14 & 82.02 & 82.05 & 81.69 & 81.87 \\
                                    & B0/Inc20   & 86.70 & 80.75 & 80.78 & 80.43 & 80.60 \\
\datasetpair{CUB200}                & B100/Inc20 & 83.27 & 81.04 & 81.06 & 80.87 & 80.96 \\
\appshade                           & B0/Inc10   & 93.39 & 89.35 & 89.80 & 85.21 & 87.44 \\
\appshade \datasetpair{UCF101}      & B50/Inc10  & 92.61 & 89.66 & 90.18 & 84.82 & 87.42 \\
                                    & B0/Inc30   & 84.90 & 78.49 & 78.43 & 79.02 & 78.72 \\
\datasetpair{SUN397}                & B150/Inc30 & 81.51 & 78.48 & 78.37 & 79.37 & 78.87 \\
\appshade                           & B0/Inc10   & 89.53 & 84.00 & 84.48 & 79.69 & 82.02 \\
\appshade \datasetpair{Food101}     & B50/Inc10  & 86.92 & 84.12 & 84.41 & 81.50 & 82.93 \\
                                    & B0/Inc20   & 61.13 & 49.40 & 49.59 & 47.62 & 48.59 \\
\datasetpair{ObjectNet}             & B100/Inc20 & 56.41 & 51.40 & 51.88 & 47.00 & 49.32 \\
\bottomrule
\end{tabular}
\end{appTable}

\paragraph{UCIT.}
Table~\ref{tab:ucit-ablation-full} expands Table~\ref{tab:ablations} by
task. All variants share the adapter configuration, active-rank~budget,
training schedule, task order, and evaluator. Removing the retention
step causes the largest drop on \mbox{ImageNet-R}, the first task in the stream.
The full allocator scores highest on IconQA and CLEVR and gives the~highest~final~average.

\begin{appTable}[1.26]
\captionof{table}{UCIT ablations in the default task order. Traj. and Final give
the trajectory and final averages, respectively. $F$ measures peak-to-final
forgetting. The best result in each column is shown in bold.}
\label{tab:ucit-ablation-full}
\small
\begin{tabular}{L{.172}C{.124}C{.102}C{.082}C{.09}C{.088}C{.106}C{.086}C{.084}C{.066}}
\toprule
& \multicolumn{6}{c}{\textbf{Final score on each task} $\boldsymbol{\mathcal A_{s,T}}\,{\uparrow}$}
& \multicolumn{3}{c}{\textbf{Stream summary}} \\
\cmidrule(lr){2-7}\cmidrule(lr){8-10}
\textbf{Variant} & \textbf{ImageNet-R} & \textbf{ArxivQA}
& \textbf{Vizcap} & \textbf{IconQA} & \textbf{CLEVR} & \textbf{Flickr30k}
& \textbf{Traj.}\,$\uparrow$ & \textbf{Final}\,$\uparrow$
& $\boldsymbol{F}\,{\downarrow}$ \\
\midrule
Fixed LoRA
& 64.63 & 81.67 & 44.54 & 68.87 & 56.67 & 57.77
& 69.76 & 62.36 & 17.17 \\
w/o Retaining
& 63.73 & 87.57 & 44.89 & 70.30 & 56.30 & \textbf{57.97}
& 69.94 & 63.46 & 15.76 \\
w/o Reallocation
& \textbf{86.73} & 88.37 & \textbf{46.07} & 72.63
& 56.20 & 57.53 & 71.58 & 67.92 & 8.99 \\
w/o Reactivation
& 86.70 & \textbf{89.70} & 45.65 & 70.93
& 55.63 & 57.31 & 71.49 & 67.65 & 8.98 \\
\midrule
\appshade \textbf{Full \method{}}
& 85.23 & 87.63 & 45.48 & \textbf{74.07} & \textbf{62.10} & 57.27
& \textbf{71.89} & \textbf{68.63} & \textbf{7.73} \\
\bottomrule
\end{tabular}
\end{appTable}

\clearpage
\subsection{Retention and Inactive Entry}

\paragraph{Historical protection.}
Historical scores determine which directions to reserve and also
contribute to the allocation scores of unreserved directions. We vary
these two uses separately in Table~\ref{tab:entry-controls}(a).
Reserving slots without suppressing gradients leads to about as much
forgetting as removing retention. Suppressing the gradients of reserved
directions preserves most of the final accuracy even when the \mbox{allocation score omits history.}

\paragraph{Inactive entry.}
We compare three rules with paired training seeds 101, 202, and 303 at a
fixed class order. History-only entry ranks inactive directions by $h_i^{t-1}$.
The random rule matches the number of unreserved inactive directions
that the full rule would admit from the same state at each allocation.
Module-conditioned entry gives the highest mean final accuracy on
CIFAR100. On ImageNet-R, the three means are close, with the lowest
mean forgetting under module-conditioned entry.

\begin{appTable}
\captionof{table}{Final accuracy and forgetting on CIFAR100 B0/Inc10 and
ImageNet-R B0/Inc20. Panel (a) uses the reference run.
Retention alone omits history from the allocation score. Panels (b) and (c)
report the mean and sample standard deviation across three paired seeds. Bold marks the best values per panel.}
\label{tab:entry-controls}
\small
\begin{tabular}{L{.44}C{.28}C{.28}}
\toprule
\textbf{(a) Retention on CIFAR100} & \textbf{Final accuracy}\,$\uparrow$
& \textbf{Forgetting}\,$\downarrow$ \\
\midrule
\appshade Full \method{}             & \textbf{80.82} & \textbf{6.86} \\
Retention only             & 80.09 & 9.62 \\
History score only         & 74.13 & 21.63 \\
Reservation without protection & 74.06 & 21.79 \\
\end{tabular}\par\nointerlineskip
\begin{tabular}{L{.28}*{4}{C{.18}}}
\midrule[.65pt]
& \multicolumn{2}{c}{\textbf{(b) CIFAR100}}
& \multicolumn{2}{c}{\textbf{(c) ImageNet-R}} \\
\cmidrule(lr){2-3}\cmidrule(lr){4-5}
\textbf{Inactive entry rule}
& \textbf{Final}\,$\uparrow$ & $\boldsymbol F\,{\downarrow}$
& \textbf{Final}\,$\uparrow$ & $\boldsymbol F\,{\downarrow}$ \\
\midrule
\appshade Module-conditioned & $\mathbf{80.50}\pm0.27$ & $\mathbf{7.73}\pm0.22$ & $82.01\pm0.45$ & $\mathbf{5.61}\pm0.62$ \\
History-only & $79.45\pm0.22$ & $9.78\pm0.40$ & $\mathbf{82.06}\pm0.37$ & $6.12\pm0.40$ \\
Count-matched random & $79.86\pm0.25$ & $9.91\pm0.29$ & $82.04\pm0.30$ & $6.36\pm0.31$ \\
\bottomrule
\end{tabular}
\end{appTable}

\subsection{Training Seeds and Class Orders}

\paragraph{Paired training seeds.}
We compare \method{} and BOFA on CUB200 (B0/Inc20) and on Cars and
UCF101 (B0/Inc10). We fix the class order with seed 1993 and pair runs by
training seed (101, 202, 303, 404, and~505). We compute the accuracy
difference within each pair before averaging. \method{} achieves higher
final accuracy in all 15 pairs. For each dataset, the confidence
interval for the mean gain lies above zero
(Table~\ref{tab:seed-order-controls}). On CUB200, the interval for
incremental accuracy includes zero.

\paragraph{Class orders.}
We hold the training seed fixed and shuffle the classes with seeds
1993, 42, and 2024. Across the three orders, \method{} achieves higher
mean final accuracy and lower mean forgetting than Fixed LoRA on both
datasets. For each dataset, we keep the default allocator settings fixed across
all training~seeds~and~class~orders.

\begin{appTable}
\captionof{table}{CLIP-CIL results across seeds and class orders. Panels (a) and (b)
report mean accuracies over five paired seeds and the mean difference
(\method{} minus BOFA) in percentage points with its 95\% $t$-interval.
Panel (c) averages three class orders with training seed 101. Bold marks
the better mean.}
\label{tab:seed-order-controls}
\small
\begin{tabular}{L{.124}*{2}{C{.09}C{.099}C{.249}}}
\toprule
& \multicolumn{3}{c}{\textbf{(a) Final accuracy}}
& \multicolumn{3}{c}{\textbf{(b) Incremental accuracy}} \\
\cmidrule(lr){2-4}\cmidrule(lr){5-7}
\textbf{Dataset}
& \textbf{BOFA} & \textbf{\method{}} & \textbf{Diff. [95\% CI]}
& \textbf{BOFA} & \textbf{\method{}} & \textbf{Diff. [95\% CI]} \\
\midrule
CUB200 & 80.580 & \textbf{80.764} & $+0.184\;[0.123,0.245]$ & \textbf{86.677} & 86.667 & $-0.010\;[-0.029,0.009]$ \\
Cars & 90.168 & \textbf{90.498} & $+0.330\;[0.166,0.494]$ & 94.260 & \textbf{94.405} & $+0.145\;[0.111,0.180]$ \\
UCF101 & 88.780 & \textbf{89.374} & $+0.594\;[0.330,0.858]$ & 93.223 & \textbf{93.459} & $+0.237\;[0.126,0.348]$ \\
\end{tabular}\par\nointerlineskip
\begin{tabular}{L{.30}*{4}{C{.175}}}
\midrule[.65pt]
\textbf{(c) Three class orders} & \multicolumn{2}{c}{\textbf{Fixed LoRA}}
& \multicolumn{2}{c}{\textbf{\method{}}} \\
\cmidrule(lr){2-3}\cmidrule(lr){4-5}
\textbf{Dataset} & \textbf{Final}\,$\uparrow$ & $\boldsymbol F\,{\downarrow}$
& \textbf{Final}\,$\uparrow$ & $\boldsymbol F\,{\downarrow}$ \\
\midrule
CIFAR100   & 70.37 & 26.47 & \textbf{80.45} & \textbf{7.87} \\
ImageNet-R & 80.92 & 8.05  & \textbf{81.76} & \textbf{6.06} \\
\bottomrule
\end{tabular}
\end{appTable}

\clearpage
\subsection{Allocator Settings and Stream Length}

\paragraph{Sensitivity.}
We vary one setting at a time. On CIFAR100 B0/Inc10, we vary
$p_{\min}$, $p_{\max}$, $\rho$, $\lambda$, $\beta$, or the number of
scoring epochs. On ImageNet-R B0/Inc20, we vary $p_{\max}$, $\rho$,
or $\lambda$. Every setting in Table~\ref{tab:unknown-horizon}(a)
exceeds the Fixed LoRA baseline in final accuracy.

\paragraph{Unknown task horizons.}
When task boundaries are observed but $T$ is unknown, let $C_t$ count
all classes seen through task $t$, with $C_0=0$. We replace the progress
term in Eq.~\eqref{eq:supp-retention} by the fraction of these classes
seen before the current task.
\begin{equation}
p_t=p_{\min}+(p_{\max}-p_{\min})\frac{C_{t-1}}{C_t}.
\label{eq:online-retention}
\end{equation}
The online schedule reduces forgetting relative to Fixed LoRA on
all three streams. On 40-task ImageNet-R, it gives the lowest
forgetting but slightly lower final accuracy than Fixed LoRA.

\begin{appTable}[1.19]
\captionof{table}{CLIP-CIL sensitivity and retention schedules. Panel (a)
shows the range of final accuracy when varying one setting at a time. In (b), parentheses give
the task count. Known $T$ uses Eq.~\eqref{eq:supp-retention} and
Online uses Eq.~\eqref{eq:online-retention}. Bold marks the best final
accuracy and lowest forgetting per stream.}
\label{tab:unknown-horizon}
\small
\begin{tabular}{L{.31}C{.18}C{.20}C{.31}}
\toprule
\textbf{(a) Sensitivity by dataset} & \textbf{Settings}
& \textbf{Fixed LoRA} & \textbf{\method{} range} \\
\midrule
CIFAR100 & 13 & 73.96 & 79.24--80.86 \\
ImageNet-R & 6 & 81.13 & 82.07--82.60 \\
\end{tabular}\par\nointerlineskip
\begin{tabular}{L{.25}*{6}{C{.125}}}
\midrule[.65pt]
\textbf{(b) Long streams} & \multicolumn{2}{c}{\textbf{Fixed LoRA}}
& \multicolumn{2}{c}{\textbf{Known $T$}}
& \multicolumn{2}{c}{\textbf{Online}} \\
\cmidrule(lr){2-3}\cmidrule(lr){4-5}\cmidrule(lr){6-7}
\textbf{Dataset (tasks)} & \textbf{Final}\,$\uparrow$ & $\boldsymbol F\,{\downarrow}$
& \textbf{Final}\,$\uparrow$ & $\boldsymbol F\,{\downarrow}$
& \textbf{Final}\,$\uparrow$ & $\boldsymbol F\,{\downarrow}$\\
\midrule
CIFAR100 (20)   & 72.24 & 21.87 & \textbf{76.42} & \textbf{13.57} & 76.15 & 13.86 \\
ImageNet-R (20) & 81.43 & 7.65 & 82.10 & 5.83 & \textbf{82.17} & \textbf{5.61} \\
ImageNet-R (40) & 82.13 & 6.96 & \textbf{82.37} & 5.79 & 82.00 & \textbf{5.56} \\
\bottomrule
\end{tabular}
\end{appTable}

\subsection{UCIT Task Orders and Backbones}

\paragraph{Task order.}
We train \method{} on LLaVA-v1.5-7B with three permutations of the
six UCIT tasks. We use the same evaluator for each task across
orders. Table~\ref{tab:backbone-orders} shows that the default order
gives the highest final average and the lowest forgetting. The order
that begins with IconQA and Flickr30k (IFRCAV) gives the highest
trajectory average but also the most forgetting.

\paragraph{Backbone.}
We repeat the six-task comparison with Fixed LoRA on
Qwen2.5-VL-7B-Instruct in the default order. On this backbone,
\method{} improves both the trajectory and final averages and
reduces forgetting. The largest gain comes from ImageNet-R, the first task in the stream.
Final scores also rise on Vizcap and CLEVR and fall slightly on
ArxivQA, IconQA, and Flickr30k.

\begin{appTable}[1.19]
\captionof{table}{UCIT task orders and backbones. Panel (a) compares task
orders for \method{} on LLaVA. Panels (b) and (c) give aggregate and
per-task results on Qwen in the default order. The letters R, A, V, I, C, and F denote ImageNet-R, ArxivQA, Vizcap, IconQA, CLEVR, and Flickr30k.
Bold marks the best value in each panel.}
\label{tab:backbone-orders}
\small
\begin{tabular}{L{.30}L{.235}C{.176}C{.166}C{.123}}
\toprule
\textbf{Backbone} & \textbf{Order or method} & \textbf{Traj. avg.}\,$\uparrow$
& \textbf{Final avg.}\,$\uparrow$ & $\boldsymbol F\,{\downarrow}$ \\
\midrule
\textbf{(a)} LLaVA-v1.5-7B & RAVICF (default) & 71.89 & \textbf{68.63} & \textbf{7.73} \\
& AIRFCV & 71.81 & 68.17 & 9.48 \\
& IFRCAV & \textbf{72.00} & 67.32 & 11.16 \\
\midrule
\textbf{(b)} Qwen2.5-VL-7B-Instruct & Fixed LoRA & 81.14 & 77.07 & 9.26 \\
\appshade & \method{} & \textbf{83.65} & \textbf{81.45} & \textbf{4.32} \\
\end{tabular}\par\nointerlineskip
\begin{tabular}{L{.177}C{.16}C{.138}C{.119}C{.127}C{.122}C{.157}}
\midrule[.65pt]
\textbf{(c) Method} & \textbf{ImageNet-R}\,$\uparrow$
& \textbf{ArxivQA}\,$\uparrow$ & \textbf{Vizcap}\,$\uparrow$
& \textbf{IconQA}\,$\uparrow$ & \textbf{CLEVR}\,$\uparrow$ & \textbf{Flickr30k}\,$\uparrow$\\
\midrule
Fixed LoRA & 63.13 & \textbf{95.77} & 49.03 & \textbf{97.27}
& 99.60 & \textbf{57.62} \\
\appshade \method{} & \textbf{86.17} & 95.40 & \textbf{53.49} & 96.70
& \textbf{99.73} & 57.23 \\
\bottomrule
\end{tabular}
\end{appTable}

\end{document}